\documentclass[11pt,a4paper]{article}
\usepackage[hmargin=23mm,top=22mm,bottom=23mm]{geometry}
\usepackage[T1]{fontenc}
\usepackage{amsmath,amssymb,amsthm,lmodern,microtype}
\usepackage{etoolbox}
\usepackage[hidelinks]{hyperref}
\hypersetup{
 pdftitle={Quadratic Lower Bound for Recursive Teaching Dimension of Finite VC Classes},
 pdfkeywords={recursive teaching dimension, VC dimension, teaching sets, lower bounds}}
\newcommand{\authorone}{Zhengbin Chen}
\newcommand{\universityone}{Shanghai University of Finance and Economics}
\newcommand{\emailone}{zbchen2005@gmail.com}

\newcommand{\authortwo}{Yunsen Liang}
\newcommand{\universitytwo}{Gaoling School of Artificial Intelligence, Renmin University of China}
\newcommand{\emailtwo}{miraclysyunsenl@gmail.com}

\newcommand{\authorthree}{Xinyu Wang}
\newcommand{\universitythree}{Shenzhen International Graduate School, Tsinghua University}
\newcommand{\emailthree}{xy-w26@mails.tsinghua.edu.cn}

\DeclareRobustCommand{\authorcontact}[2]{#1.\enspace\href{mailto:#2}{\texttt{#2}}}
\hypersetup{pdfauthor={\authorone, \authortwo, \authorthree}}

\newcommand{\C}{\mathcal C}
\newcommand{\TD}{\operatorname{TD}}
\newcommand{\best}{\operatorname{TD}_{\min}}
\newcommand{\RT}{\operatorname{RTD}}
\newcommand{\VC}{\operatorname{VC}}
\newcommand{\ok}{\operatorname{Pass}}
\newcommand{\one}{\mathbf 1}
\newcommand{\keys}{\mathcal K}
\newcommand{\Br}{\operatorname{Br}}
\newcommand{\Words}{\mathcal P}
\newcommand{\Tags}{\mathcal Z}
\newcommand{\Lists}{\mathcal E}
\newcommand{\Lab}{\mathcal L}
\newtheorem{theorem}{Theorem}[section]
\newtheorem{corollary}[theorem]{Corollary}
\newtheorem{lemma}[theorem]{Lemma}
\theoremstyle{definition}
\newtheorem{definition}[theorem]{Definition}
\title{Quadratic Lower Bound for Recursive Teaching Dimension of Finite VC Classes}
\author{%
  \authorone\thanks{\authorcontact{\universityone}{\emailone}}
  \and
  \authortwo\thanks{\authorcontact{\universitytwo}{\emailtwo}}
  \and
  \authorthree\thanks{\authorcontact{\universitythree}{\emailthree}}%
}
\date{}
\makeatletter
\patchcmd{\@maketitle}{\vskip 2em}{\vskip 0pt}{}{}
\patchcmd{\@maketitle}{\vskip 1em}{\vskip 0pt}{}{}
\makeatother
\begin{document}
\maketitle

\begin{abstract}
For every sufficiently large $d$, we construct a finite class of
VC dimension $d$ in which every concept has teaching dimension
$\Omega(d^2)$. Since recursive teaching dimension is at least the
minimum teaching dimension, this matches the $O(d^2)$ upper bound
of Hu et al.~\cite{H}. We thus answer the question of Simon and
Zilles~\cite{SZ} in the negative and establish the optimality of
the greedy teaching algorithm~\cite{CPZ,H}.
\end{abstract}

\section{Introduction}
How many labeled examples does a teacher need to identify a concept
in a finite class $\C$? In the classical teaching model~\cite{GK},
the target $f\in\C$ is specified in advance. The minimum number of
examples that distinguish $f$ from all other concepts in $\C$ is its
teaching dimension $\TD(f,\C)$. Even a class of VC dimension one can
contain a concept of arbitrarily large teaching dimension. In the
class consisting of the empty set and all singletons on an $N$-point
domain with $N\ge2$, identifying the empty set requires all $N$ negative examples.
Yet a teacher free to choose the target can identify a singleton
with one positive example.

This freedom to choose the target is central to the recursive teaching
model of Zilles, Lange, Holte, and Zinkevich~\cite{Z}. In each round
one removes all concepts attaining the current minimum teaching
dimension $\best$. The largest minimum encountered is the recursive
teaching dimension $\RT(\C)$. In the example above the singletons
disappear in the first round, leaving the empty set as the only
possible target. Thus $\RT(\C)=1$.

At COLT 2015, Simon and Zilles~\cite{SZ} asked whether
$\RT(\C)=O(d)$ for every finite class of VC dimension $d$.
Equivalently, must every such class contain at least one concept
teachable with $O(d)$ examples? A linear bound on $\RT$ would
give such a concept in the first round. Conversely, a guarantee
for one concept would apply at every round, since passing to a
subclass cannot increase VC dimension.

The average teaching dimension is $O(d)$ for homogeneous halfspaces
on points in general position in $\mathbb R^d$~\cite{Cover}, but can
be of order $\sqrt{|\C|}$ in general~\cite{KLRS}.
For intersection-closed classes, Kuhlmann~\cite{K} proved
$\best(\C)\le d$. Doliwa, Fan, Simon, and Zilles~\cite{DFSZ}
strengthened this to $\RT(\C)\le d$ and proved $\RT(\C)=d$ for
finite maximum classes. Simon~\cite{Simon} proved
$d-1\le\RT(\C)\le d$ for classes of stars and of connected sets
in graphs.

Kuhlmann's examples~\cite{K} give $\RT(\C)/d\ge 3/2$.
Chen, Cheng, and Tang~\cite{CCT} improved this to $5/3$ by
constructing classes with $\VC(\C)=3k$ and $\RT(\C)=5k$ for every
positive integer $k$.

Moran, Shpilka, Wigderson, and Yehudayoff~\cite{MSWY} proved
$\RT(\C)=O(d\,2^d\log\log|\C|)$ for finite classes. Chen, Cheng,
and Tang~\cite{CCT} removed the dependence on class size, proving
$\RT(\C)\le d\,2^{d+1}$. Hu, Wu, Li, and Wang~\cite{H} subsequently
proved $\RT(\C)=O(d^2)$. We show that even the easiest concept
in the class can require $\Omega(d^2)$ examples.

\begin{theorem}\label{thm:main}
There is an absolute constant $c>0$ such that for every sufficiently
large integer $d$ there exists a finite concept class $\C$ with
\[
    \VC(\C)=d
    \qquad\text{and}\qquad
    \best(\C)=\min_{f\in\C}\TD(f,\C)\ge cd^2.
\]
\end{theorem}

\begin{corollary}\label{cor:rtd}
The maximum recursive teaching dimension among finite concept
classes of VC dimension $d$ is $\Theta(d^2)$.
\end{corollary}
\begin{proof}
The first round of recursive teaching has cost $\best(\C)$.
Thus the class in Theorem~\ref{thm:main} satisfies
$\RT(\C)\ge\best(\C)\ge cd^2$. The matching upper bound holds
for every finite class by the result of Hu et al.~\cite{H}.
\end{proof}

Compton, Pabbaraju, and Zhivotovskiy~\cite{CPZ} studied the
following greedy algorithm for constructing a teaching set.
At each step it chooses up to $k$ labeled examples that minimize
the number of surviving concepts subject to keeping at least one.
It stops when only one concept remains.

They showed that for $k=1$ the algorithm can use $\Omega(\log|\C|)$
examples even when $d\le4$. For each $k\ge2$, they constructed
classes with $d\le4k+1$ on which it uses
$\Omega_k(\log\log|\C|)$ examples. They also observed that a
slight modification of the argument of Hu et al.~\cite{H} gives
an $O(d^2)$ bound for a suitable $k=\Theta(d)$.
On the classes in Theorem~\ref{thm:main}, every teaching
algorithm must use $\Omega(d^2)$ examples even when it can choose
the target. Thus the greedy algorithm attains the optimal order
$\Theta(d^2)$.

\section{Preliminaries}\label{sec:prelim}
Write $[m]=\{1,\ldots,m\}$ and let $\one\{A\}$ denote the indicator
of a condition $A$. Logarithms are base two unless written as $\ln$.
A concept on a finite set $X$ is a function $f:X\to\{0,1\}$.
A concept class is a nonempty set $\C\subseteq\{0,1\}^X$.
For $S\subseteq X$, write $f|_S$ for the restriction of $f$ to $S$.

\begin{definition}[Shattering and VC dimension]\label{def:vc}
The class $\C$ \emph{shatters} a set $S\subseteq X$ if
$\{f|_S:f\in\C\}=\{0,1\}^S$. Its \emph{VC dimension} is
\[
  \VC(\C)=\max\{|S|: S\subseteq X \text{ and } \C \text{ shatters } S\}.
\]
\end{definition}

\begin{definition}[Teaching dimension~\cite{GK}]\label{def:td}
A set $S\subseteq X$ is a \emph{teaching set} for $f\in\C$ if every
$g\in\C$ satisfying $g|_S=f|_S$ equals $f$. We identify $S$ with the
labeled examples $\{(x,f(x)):x\in S\}$. The \emph{teaching dimension}
of $f$ and the \emph{minimum teaching dimension} of $\C$ are
\[
  \TD(f,\C)=\min\{|S|: S\text{ is a teaching set for }f\text{ in }\C\},
  \qquad
  \best(\C)=\min_{f\in\C}\TD(f,\C).
\]
\end{definition}

\begin{definition}[Recursive teaching dimension~\cite{Z}]\label{def:rtd}
Set $\C_1=\C$. While $\C_i\ne\varnothing$, remove all concepts of
minimum teaching dimension in $\C_i$ by setting
\[
  \C_{i+1}=\C_i\setminus\{f\in\C_i:\TD(f,\C_i)=\best(\C_i)\}.
\]
The \emph{recursive teaching dimension} is
$\RT(\C)=\max_{i:\,\C_i\ne\varnothing}\best(\C_i)$.
\end{definition}

\begin{lemma}[{\cite{DFSZ}}]\label{lem:subclass}
For every nonempty finite concept class $\C$,
\[
  \RT(\C)=\max_{\varnothing\ne\mathcal F\subseteq\C}\best(\mathcal F).
\]
\end{lemma}
\begin{proof}
Each nonempty $\C_i$ is a subclass of $\C$, so the left-hand side is
at most the right-hand side. Conversely, fix a nonempty $\mathcal F\subseteq\C$
and let $i$ be the first round that removes some $f\in\mathcal F$.
Then $\mathcal F\subseteq\C_i$, so
\[
  \best(\mathcal F)\le\TD(f,\mathcal F)\le\TD(f,\C_i)
  =\best(\C_i)\le\RT(\C). \qedhere
\]
\end{proof}

To prove Theorem~\ref{thm:main}, we construct classes satisfying
\[
              \best(\C)\ge n^2 \qquad\text{and}\qquad \VC(\C)=O(n).
\]
Section~\ref{sec:finish} chooses $n=\Theta(d)$ and adjusts the
VC dimension to exactly $d$.

\section{The Construction and the Teaching Lower Bound}\label{sec:matrix}

Fix an integer $n\ge3$ and put $L=n^2$ and $C=n^4$. We will
index concepts $f_R$ by parameters $R$ with $L$ coordinates.
Given $R$ and fewer than $L$ sample points, we want to change
one coordinate of $R$ while preserving all the sample labels.

We evaluate $f_R(x)$ one level at a time, from $L$ down to $1$.
At each level a source specifies a main address and several
branch addresses. An input that takes a branch continues in a
state specified by that branch. To change a coordinate of $R$,
we will make the old main address a branch of a new source and
prescribe the same continuation as before.

This requires freedom to choose a source for one address. For
the VC bound we also want two distinct addresses to determine
at most one common source. We obtain both properties from lines
over a finite field. The slope encodes a continuation and a color
in $[C]$, which we will use to preserve the sample labels.

Set $Y_0=\{*\}$. For $i=1,\ldots,L$, let $T_i=Y_{i-1}\times[C]$,
choose a finite field $F_i$ of size at least $|T_i|$, and fix
an injection $\iota_i:T_i\hookrightarrow F_i$. Define
\[
 A_i=\mathbb Z_3\times T_i\times F_i,\qquad Y_i=A_i\times Y_{i-1}.
\]
Take $X=Y_L$. For $R,x\in X$ write $R=(\rho_L,\ldots,\rho_1,*)$ and
$x=(x_L,\ldots,x_1,*)$, where $\rho_i,x_i\in A_i$. We write
$R_{<i}=(\rho_{i-1},\ldots,\rho_1,*)\in Y_{i-1}$, with $R_{<1}=*$.

\begin{definition}[Main and branch addresses]\label{def:addresses}
For a \emph{source} $a=(b,t,v)\in A_i$, the main address is $a$
and the set of branch addresses is
\[
 \Br_i(a)=
 \{(b+1,u,v+\iota_i(t)\iota_i(u)):u\in T_i\}.
\]
The first coordinate is taken modulo three. We call $a$ a source
for $p\in A_i$ if $p\in\{a\}\cup\Br_i(a)$. Every branch of $a$
uses the same pair $t=(y',c)\in Y_{i-1}\times[C]$.
\end{definition}

Thus the branches of $a$ lie on the line of slope $\iota_i(t)$
and intercept $v$ in the last two coordinates. The first coordinate
distinguishes the main address from the branches.

\begin{lemma}\label{lem:source}
For each $p\in A_i$ and $t\in T_i$ there is a unique source $a$
with second coordinate $t$ and $p\in\Br_i(a)$. Any two distinct
addresses in $A_i$ have at most one common source.
\end{lemma}
\begin{proof}
For $p=(b',u,v')$ the required source is
$(b'-1,t,v'-\iota_i(t)\iota_i(u))$, obtained by solving for
the first coordinate and the intercept.

Now suppose two distinct addresses have a common source $(b,t,v)$.
If their first coordinates differ, they are $b$ and $b+1$ in
some order. Only one ordering has difference $1$ modulo three,
so we can identify the main address, which is the source. Otherwise both are branches.
Their last two coordinates, after applying $\iota_i$ to the
second coordinate, give distinct points on the line
$\eta=v+\iota_i(t)\xi$ in $F_i^2$. These points determine
$v$ and $\iota_i(t)$. Injectivity recovers $t$, and the common
first coordinate determines $b$.
\end{proof}

At a branch we record its level and color. We list these records
in increasing order of level, so a new branch above all the others
will append a single term to the list.

\begin{definition}[Jump and word]\label{def:word}
A \emph{jump} is a pair $a=(i,c)\in[L]\times[C]$ with \emph{level}
$\ell(a)=i$ and \emph{color} $\chi(a)=c$. A \emph{word} is a
sequence of jumps in strictly increasing order of level. Let
$\Words$ denote the set of all words, including the empty word
$\varepsilon$.
\end{definition}

\begin{samepage}
\begin{definition}[Route]\label{def:route}
For $R,x\in X$, start at $Q_L=R$. For $i=L,\ldots,1$, write
the current state as $Q_i=(a,y)\in A_i\times Y_{i-1}$, where
$a=(b,(y',c),v)$.
\begin{enumerate}
\item If $x_i=a$, set $Q_{i-1}=y$ and record nothing (a main step).
\item If $x_i\in\Br_i(a)$, set $Q_{i-1}=y'$ and record the jump
$(i,c)$ (a branch step).
\item Otherwise the route is invalid and stops.
\end{enumerate}
The route is valid if it reaches $Q_0=*$. In that case $P(R,x)$
is the word of recorded jumps in increasing order of level.
\end{definition}
\end{samepage}

If $x_j=\rho_j$ for all $j>i$, every step above $i$ is main and
$Q_i=(\rho_i,R_{<i})$. Once a branch is taken, the next state is
specified by the source at that step and can differ from the
corresponding suffix of $R$.

For $x_i=(b_i,u_i,v_i)$ define the \emph{tag} of $x$ by
$z_x=(b_1,\ldots,b_L)\in\Tags$, where $\Tags=\mathbb Z_3^L$.
For fixed $R$, valid routes with the same tag have the same word.
Indeed, at a source with first coordinate $b$, a tag entry of $b$
forces a main step and $b+1$ forces a branch step. All branches
of a source give the same next state and color. Induction from
level $L$ down proves the claim.

Write $P|_I$ for the subsequence of jumps at levels in $I$, and
$P_{>i}$ and $P_{\le i}$ for the restrictions to levels above $i$
and at most $i$, respectively. Write $QP$ for concatenation when
every level of $Q$ lies below every level of $P$.

We group the $L$ levels into $n$ blocks of size $n$. When we
append a jump, we want its color to matter only for words that
already have a jump in the same block. This is why we will test
pairs of consecutive jumps within a block.

\begin{definition}[Blocks and edges]\label{def:edges}
Partition $[L]$ into the $n$ blocks $I_q=\{(q-1)n+1,\ldots,qn\}$,
$q\in[n]$. If $P|_{I_q}=(a_1,\ldots,a_t)$, its edges are
$a_i\to a_{i+1}$ for $1\le i<t$. In $a\to b$, the \emph{lower
jump} is $a$ and the \emph{upper jump} is $b$. The \emph{edge list}
$E(P)$ consists of all edges in increasing order of lower level.
\end{definition}

For example, let $P=(a,b,c)$ with $a=(1,2)$, $b=(3,1)$ and
$c=(n+1,4)$. Then $E(P)=(a\to b)$ since $c$ lies in the next block.
Appending $d=(n+2,3)$ gives the edge list $(a\to b,c\to d)$.

In general $E(QP)$ consists of $E(Q)$, possibly one connecting
edge, and $E(P)$, in that order. The connecting edge joins the last
jump of $Q$ to the first of $P$ exactly when both exist and share
a block. Thus appending one jump adds at most one edge.

Write $P\cdot(i,c)$ for the result of appending $(i,c)$ to a word
whose levels all lie below $i$. We will label each valid route by
a function of its tag and word. The first condition below lets us
pass to a suffix in the VC argument. The other two allow the
same change of parameter to preserve many labels at once.

\begin{definition}[Acceptance rule]\label{def:accept}
An acceptance rule is a map $\ok:\Tags\times\Words\to\{0,1\}$.
We say that $z$ accepts $P$ if $\ok(z,P)=1$. We require the
following properties.
\begin{enumerate}
\item For every $z$, $\ok(z,\varepsilon)=1$ and
$\ok(z,QP)\le\ok(z,P)$ whenever $QP$ is a word.
\item If $E(P\cdot(i,c))=E(P)$, then
$\ok(z,P\cdot(i,c))=\ok(z,P)$ for every $z$.
\item For any $i\in[L]$ and any $m<n$ pairs
$(z_j,P_j)\in\Tags\times\Words$ whose words have all levels
below $i$, there exists $c\in[C]$ such that
\[
   \ok(z_j,P_j\cdot(i,c))=\ok(z_j,P_j)\qquad (1\le j\le m).
\]
\end{enumerate}
\end{definition}

For now fix any such rule. Section~\ref{sec:tests} constructs the
one we will use. For $R,x\in X$ define
\[
 f_R(x)=
 \begin{cases}
   \ok(z_x,P(R,x)) & \text{if the route for }(R,x)\text{ is valid},\\
   0 & \text{otherwise},
 \end{cases}
 \qquad \C=\{f_R:R\in X\}\subseteq\{0,1\}^X .
\]
For $x=R$ every step is main, so $f_R(R)=1$. In fact $R\mapsto f_R$
is injective. If $R\ne R'$, let $i$ be the highest level where
$\rho_i\ne\rho'_i$. The routes for $(R,R')$ and $(R',R)$ take only
main steps above $i$. If both were valid at $i$, we would have
$\rho'_i\in\Br_i(\rho_i)$ and $\rho_i\in\Br_i(\rho'_i)$, which
would give $2=0$ in $\mathbb Z_3$. Thus $f_R(R')=0$ or
$f_{R'}(R)=0$. The two functions differ at $R'$ or at $R$.

For $R,x\in X$ put
\[
       j_R(x)=\max\bigl(\{j\in[L]:x_j\ne\rho_j\}\cup\{0\}\bigr).
\]
Thus $j_R(R)=0$. For $x\ne R$ the route first leaves the main
addresses at $j_R(x)$, either by taking a branch or by becoming
invalid.

\begin{lemma}\label{lem:teach}
For every acceptance rule satisfying Definition~\ref{def:accept}
and every $R\in X$, $\TD(f_R,\C)\ge n^2$.
\end{lemma}
\begin{proof}
Fix $R\in X$ and $S\subseteq X$ with $|S|<n^2$. We construct
a different parameter that preserves every label on $S$.

\emph{Choosing a coordinate.}
Each $x$ contributes to at most one of the $n$ sets
$S_q=\{x\in S:j_R(x)\in I_q\}$. Since $\sum_q|S_q|<n^2$, some
$S_q$ has size less than $n$. Write $I=I_q$. As $I$ has $n$ levels,
we can choose $i\in I$ distinct from every $j_R(x)$, $x\in S$.

\emph{Replacing the source.}
For each $c\in[C]$, Lemma~\ref{lem:source} gives a source $a_c$
whose second coordinate is $(R_{<i},c)$ and for which
$\rho_i\in\Br_i(a_c)$. Set
\[
             R^{(c)}=(\rho_L,\ldots,\rho_{i+1},a_c,R_{<i}).
\]
Here the last entry denotes the entire suffix below $i$.

\emph{Effect on the sample.}
If $j_R(x)>i$, both routes reach the same source at $j_R(x)$.
They either stop there or take the same branch, which fixes the
entire next state independently of the change at $i$. Thus the
label agrees for every $c$.

If $j_R(x)<i$, both routes take main steps above $i$ and read
$x_i=\rho_i$ at $i$. The old route takes a main step and the new
one a branch step. Both continue in $R_{<i}$. They are therefore
either both invalid or both valid, and in the latter case
\[
             P(R^{(c)},x)=P(R,x)\cdot(i,c).
\]
This also covers $x=R$ if it belongs to $S$.

\emph{Choosing one color.}
The appended jump creates an edge precisely when the old word
is nonempty and its highest jump lies in $I$. For a valid route
with a nonempty word, this highest jump is at $j_R(x)$. Hence
only points of $S_q$ can gain an edge. Which points do so is
independent of $c$.

Apply Definition~\ref{def:accept}(iii) to the pairs $(z_x,P(R,x))$
for these fewer than $n$ points. All their jumps are below $i$,
so one color preserves all their labels. Part (ii) handles every
append that creates no edge. Invalid routes still have label zero.
Thus $f_{R^{(c)}}|_S=f_R|_S$. Since $a_c\ne\rho_i$, the two
functions are distinct, so $S$ does not teach $f_R$.
\end{proof}

\section{From Shattering to a Common Word}\label{sec:extract}

How large can the VC dimension be if we impose only the three
conditions of Definition~\ref{def:accept}? The rule $\ok\equiv1$
satisfies them all, yet the resulting class shatters $L$ points.
To see this, fix $R\in X$. For each $i\in[L]$, choose $x^{(i)}$
that follows the main addresses above level $i$, takes one
branch at $i$, and then follows the main addresses of its new
state. These points are distinct since $j_R(x^{(i)})=i$.

To give label zero precisely to the points indexed by
$J\subseteq[L]$, perform the replacements in the proof of
Lemma~\ref{lem:teach} at the levels in $J$ in increasing order.
Use the current suffix below each level as the continuation.
At level $i$ the old source is still $\rho_i$, say with first
coordinate $b$. The address of $x^{(i)}$ there starts with $b+1$,
but the new source allows only $b-1$ and $b$. Hence $x^{(i)}$
becomes invalid. For $j>i$, the branch at $j$ already determines
the continuation of $x^{(j)}$. For $j<i$, the new branch at $i$
takes $x^{(j)}$ to the same state as before. Thus the change at
$i$ preserves every other label, as claimed.

To bound the VC dimension we need a rule that restricts which
jumps can occur together. A difficulty is that even for a fixed
parameter, different points can produce different words. We
will fix at most two points, called \emph{anchors}, at label one.
We choose a prefix of their addresses that remains valid for
every parameter realizing these labels. A single word $P$ records
the jumps along this prefix.

Consider a point $x$ that takes a branch at the level $\ell_x$
where we set it aside. Above $\ell_x$ it sees the jumps $P_{>\ell_x}$.
By Lemma~\ref{lem:source}, if the address at $\ell_x$ is
valid, the rest of the route will contribute a fixed word $U_x$. Since words list jumps from low to high, the
common part of the route appears at the \emph{end} of the word.

More precisely, for $x\in X$ and a nonempty word $U_x$ of highest
level $\ell_x$, define $\lambda_x:\Words\to\{0,1\}$ by
\begin{equation}\label{eq:labels}
 \lambda_x(P)=\one\{P\text{ has no jump at }\ell_x\}\,
                \ok(z_x,U_xP_{>\ell_x}).
\end{equation}
For $Z\subseteq\Tags$, let
$\mathcal W(Z)=\{P\in\Words:\ok(z,P)=1\text{ for every }z\in Z\}$.
The next lemma fixes a further $b$ labels at one. Their tags
constrain $P$, while $b$ remaining labels can still be prescribed
arbitrarily.

\begin{lemma}\label{lem:extract}
Suppose $\C$ shatters $S\subseteq X$ with $|S|=2b+2$ for an
integer $b\ge1$. There exist $Z\subseteq\Tags$ and $V\subseteq S$
with $|Z|=|V|=b$, and nonempty words $U_x$ for $x\in V$, such that
\[
       \{(\lambda_x(P))_{x\in V}:P\in\mathcal W(Z)\}=\{0,1\}^V .
\]
\end{lemma}
\begin{proof}
By shattering, choose $R\in X$ with $f_R(x)=1$ for every $x\in S$.

\emph{Selecting a common prefix.}
Start at level $L$ with active set $A=S$ and empty prefix.
At level $i$, the active points agree on the chosen prefix
$(p_L,\ldots,p_{i+1})$. Under $R$ their routes therefore reach
the same state $Q_i$ with source $a$. If $|A|=1$, take its point
as the sole anchor and stop. Otherwise put $D_i=\{x_i:x\in A\}$.
Every address in $D_i$ is valid since $f_R=1$ on $S$.
\begin{enumerate}
\item If $D_i$ is a singleton, take its element as $p_i$.
\item If $|D_i|\ge2$ and $a\in D_i$, take $p_i=a$ and remove
from $A$ all points with $x_i\ne a$.
\item If $|D_i|\ge2$ and $a\notin D_i$, designate two points
with distinct $i$th addresses as anchors. Remove all other points
of $A$ and stop without adding $p_i$.
\end{enumerate}
In (i) and (ii) continue at $i-1$. If level zero is reached,
the active points agree everywhere, so only one remains and it
is the anchor. For each removed point $x$, let $\ell_x$ be its
level of removal. This level is measured along the chosen prefix,
which may itself take branches in (i). In both (ii) and (iii),
$x$ takes a branch at $\ell_x$. Thus $U_x=P(R,x)_{\le\ell_x}$
is nonempty and ends at level $\ell_x$.

\emph{Reading the labels.}
Fix $R'\in X$ with $f_{R'}=1$ on the anchors. Each anchor
starts with the selected prefix, so every step along it is valid
under $R'$. Let $P'$ record its jumps under $R'$ in increasing
order of level. We claim that for every removed point $x$,
\[
                        f_{R'}(x)=\lambda_x(P').
\]

Put $i=\ell_x$. Above $i$, the point $x$ agrees with the prefix
and contributes $P'_{>i}$. Suppose $x$ was removed in (ii).
Under $R$, the distinct addresses $p_i$ and $x_i$ had common
source $p_i$. If $p_i$ is still main under $R'$, the source at
$i$ is again $p_i$. Thus $x_i$ selects the same branch, fixes the
same color and next state, and gives the same lower word $U_x$.
In this case $P(R',x)=U_xP'_{>i}$.

If $p_i$ is now a branch, $x_i$ must be invalid. Indeed, validity
would give $p_i$ and $x_i$ a second common source, contradicting
Lemma~\ref{lem:source}. This is precisely the case in which $P'$
has a jump at $i$, explaining the indicator in~\eqref{eq:labels}.

In (iii) the two distinct anchor addresses at $i$ are valid under
both parameters. Lemma~\ref{lem:source} again forces the same
source, so $x$ contributes $U_x$ from level $i$ down. The prefix
ends above $i$, so $P'$ has no jump there. This proves the formula
in both cases.

\emph{Choosing $Z$ and $V$.}
Removed points have distinct tags. At different removal levels,
their tags differ at the higher level, where one takes a branch
and the other takes a main step under $R$. At the same level,
equal tags would imply equal words under $R$ and hence equal
$U_x$. By~\eqref{eq:labels} such points would have equal labels
whenever the anchors are positive, contradicting shattering.

At most two points are anchors. Order any $2b$ removed points
$x^1,\ldots,x^{2b}$ by nondecreasing $\ell_x$, breaking ties
arbitrarily. Put
\[
 Z=\{z_{x^j}:1\le j\le b\},\qquad
 V=\{x^{b+1},\ldots,x^{2b}\},\qquad e=\ell_{x^b}.
\]
Prescribe any labeling of $V$. By shattering, some $R'$ realizes
this labeling and gives label one to the anchors and to
$x^1,\ldots,x^b$. Form $P'$ as above and set $P=P'_{>e}$.

For $x\in V$ we have $\ell_x\ge e$, so
$P_{>\ell_x}=P'_{>\ell_x}$. The indicator in~\eqref{eq:labels}
also stays the same. The only possible discrepancy is at
$\ell_x=e$, and $\lambda_{x^b}(P')=1$ rules out a jump at $e$.
Hence $\lambda_x(P)=f_{R'}(x)$ throughout $V$.

For each of the first $b$ points $x$, we have $\ell_x\le e$.
Its tag accepts $U_xP'_{>\ell_x}$, which ends in $P$.
Definition~\ref{def:accept}(i) implies that the tag also accepts
$P$. Thus $P\in\mathcal W(Z)$, proving the lemma.
\end{proof}

Fix the data from Lemma~\ref{lem:extract}. We count the possible
edge lists and the labelings for each list separately. Define
\[
 \Lists(Z)=\{E(P):P\in\mathcal W(Z)\},\qquad
 \Lab_E=\{(\lambda_x(P))_{x\in V}:P\in\Words,\ E(P)=E\}.
\]
Every word with list $E$ contributes to $\Lab_E$, even if some
tag in $Z$ rejects it. Hence
\begin{equation}\label{eq:split}
     2^b\le \sum_{E\in\Lists(Z)}|\Lab_E|
          \le |\Lists(Z)|\max_{E\in\Lists(Z)}|\Lab_E|.
\end{equation}
Take $b=Bn$ for a sufficiently large fixed integer $B$. With
$k_q=|\{x\in V:\ell_x\in I_q\}|$, we will obtain
\begin{align*}
 |\Lab_E| &\le \prod_{q=1}^n(k_q+2)^a
          &&\text{for every fixed list $E$ (Section~\ref{sec:tests})},\\
 |\Lists(Z)| &\le 2^{o(n)}
          &&\text{for every $Z$ of size $Bn$ (Section~\ref{sec:count})}.
\end{align*}
Here $a$ is absolute. The $k_q$ have average $B$, so the product
is at most $(B+2)^{an}$ by AM--GM. Taking $(B+2)^a<2^B$ will
contradict~\eqref{eq:split} for large $n$.

\section{Tests and Isolated Jumps}\label{sec:tests}

An edge list $E$ determines every jump in each block containing
an edge. A block without edges is empty or contains one
\emph{isolated jump}, with $nC$ choices of level and color.
Thus even the empty list represents $(1+nC)^n$ words.
To bound $|\Lab_E|$ we need only count their effects on $V$.

From now on $n=s^9$ for a sufficiently large integer $s$. We
test the color of the upper jump of each edge against at most
two rows of a matrix $D:[C]\times[C]\to\{0,1\}$. Color $c$
passes row $a$ if $D(a,c)=0$. We need three properties of $D$.
Each color should fail enough rows that it rarely passes $Bn$
independent random tests. Yet the teaching argument requires a
common passing color for any $2n$ rows. Finally, to control an
isolated jump, varying its color should give few answer patterns
on any fixed set of rows.

\begin{lemma}\label{lem:D}
Let $p=(\ln n)/(2n)$. There is a matrix $D\in\{0,1\}^{C\times C}$
with the following properties.
\begin{enumerate}
\item For each $c\in[C]$, $\sum_{a=1}^C D(a,c)\ge Cp/2$.
\item For each $A\subseteq[C]$ of size at most $2n$, some $c\in[C]$
satisfies $D(a,c)=0$ for all $a\in A$.
\item For each $A\subseteq[C]$ of size $k$,
$\bigl|\{(D(a,c))_{a\in A}:c\in[C]\}\bigr|\le(k+1)^{10}$.
\end{enumerate}
\end{lemma}
\begin{proof}
Choose the entries independently, each equal to one with probability
$p$. For a fixed column the sum has mean $Cp$. A Chernoff
bound gives probability at most $e^{-Cp/8}$ that the sum is
below $Cp/2$. Taking a union bound over the $C$ columns gives
$Ce^{-Cp/8}=o(1)$ for the probability that (i) fails.

For (ii) it suffices to treat sets of exactly $2n$ rows, since
we can extend any smaller set. On a fixed set of $2n$ rows a
column is all zero with probability
$(1-p)^{2n}\ge e^{-4np}=n^{-2}$, using $\ln(1-p)\ge-2p$ for
$p\le1/2$. The columns are independent. Taking a union bound over
row sets gives failure probability at most
\[
 \binom{C}{2n}(1-n^{-2})^C
 \le \exp(8n\ln n-n^2)=o(1).
\]

For (iii), the probability of an all-one $10\times10$ submatrix
is at most $\binom{C}{10}^2p^{100}\le C^{20}p^{100}
=O(n^{-20}(\ln n)^{100})=o(1)$. Suppose there is no such
submatrix. Fix $k$ rows. A pattern with fewer than ten ones is
specified by its support. For each set of ten rows at most nine
columns have ones on all ten. This counts every remaining pattern
at least once, so the number of patterns is at most
\[
 \sum_{j=0}^9\binom{k}{j}+9\binom{k}{10}
 \le \sum_{j=0}^{10} k^j\le(k+1)^{10},
\]
where $9\binom{k}{10}\le k^{10}$ and the constant term is $1$.
All three properties therefore hold simultaneously with positive
probability.
\end{proof}

Fix $D$ as in Lemma~\ref{lem:D}. To test an edge we select a row
of $D$ using the tag and a record of preceding edges. Consider
an isolated jump $t$ of $P$ in the block of $\ell_x$. In the word
$U_xP_{>\ell_x}$ it can appear in an edge only as the upper end
of the edge from the last jump of $U_x$. The information a later
test reads about this upper end determines how much the
test can vary with $t$.

We record the lower jump of each preceding edge in full, but
read only one threshold comparison about the upper jump. A single
comparison will give an interval constraint in
Lemma~\ref{lem:single}. Different tests can read different
comparisons of the same jump, allowing us to reconstruct it in
Lemma~\ref{lem:H}.

There are $LC=n^6=s^{54}$ jumps. Fix a bijection
$\phi:[L]\times[C]\to[s]^{54}$. For $\alpha=(v,q)\in[54]\times[s]$
define
\[
             \beta_\alpha(t)=\one\{\phi(t)_v\ge q\}.
\]
All $54s$ bits determine $t$, since $\phi(t)_v$ is the largest
$q$ with $\beta_{(v,q)}(t)=1$.

Choose two integer widths $r<W$ in $[L]$. We will specify their
values in Section~\ref{sec:count}. A width-$w$ test reads the
preceding $2w$ edges. For an edge with lower level $j$ and an
earlier edge with lower level $i$, a map
$H:[L]^2\to[54]\times[s]$ selects the comparison $H(j,i)$
applied to the earlier upper jump.

\begin{definition}[Key and test]\label{def:test}
For $P\in\Words$, write $E(P)=(a_1\to b_1,\ldots,a_N\to b_N)$.
For each $w\in\{r,W\}$ and $2w<t\le N$ put $j=\ell(a_t)$ and
define the \emph{key}
\begin{equation}\label{eq:record}
 \kappa_{t,w}=
 \left(w,j,\bigl(a_q,\beta_{H(j,\ell(a_q))}(b_q)\bigr)_{q=t-2w}^{t-1}\right).
\end{equation}
Let $\mathfrak K$ be the set of tuples $(w,j,((a_q,d_q))_{q=1}^{2w})$
with $w\in\{r,W\}$, $j\in[L]$, $a_q\in[L]\times[C]$ and
$d_q\in\{0,1\}$. Fix $h:\Tags\times\mathfrak K\to[C]$.
For tag $z$, the width-$w$ test at edge $t$ passes if
\begin{equation}\label{eq:test}
                 D\bigl(h(z,\kappa_{t,w}),\chi(b_t)\bigr)=0.
\end{equation}
Set $\ok(z,P)=1$ if all these tests pass, and $0$ otherwise.
In particular $\ok(z,P)=1$ when there are no tests.
\end{definition}

Each edge joins jumps within one block, but a window can
contain edges from several blocks. The first width-$w$ test
reads edges $1,\ldots,2w$ to test edge $2w+1$. The next test
reads edges $2,\ldots,2w+1$.

\emph{Verification of the acceptance rule.}
For any $H,h$ the empty word has no tests. Since $E(P)$ is a
suffix of $E(QP)$, every edge tested in $P$ has the same $2w$
predecessors in its window in $QP$. Its position $t$ may change,
but its lower level $j$ and hence its key in~\eqref{eq:record}
stay fixed. Thus all tests on $P$ also occur in $QP$, proving
Definition~\ref{def:accept}(i). Appending a jump preserves all
previous tests. If no edge is added, the entire list is unchanged,
proving (ii).

For (iii), appending $(i,c)$ creates at most one edge per word.
Its test rows depend only on the tag, the lower level of the
new edge and the preceding edges. In particular we can determine
these rows before choosing $c$. In~\eqref{eq:test} the new color
enters only as the column index. With two widths, $m<n$ pairs
give at most $2m<2n$ rows in total. Lemma~\ref{lem:D}(ii) supplies one
color passing all of them. Since every old test persists, both
acceptance and rejection are preserved.

We next count the labelings contributed by a single block.

\begin{lemma}\label{lem:single}
Fix $V\subseteq X$ and nonempty words $U_x$ as in~\eqref{eq:labels}.
For a block $I$ put $V_I=\{x\in V:\ell_x\in I\}$ and $k=|V_I|$.
For every fixed edge list $E$,
\[
 \bigl|\{(\lambda_x(P))_{x\in V_I}:P\in\Words,\ E(P)=E\}\bigr|
 \le (k+2)^a
\]
for an absolute constant $a$ independent of $r,W,H,h$ and $n$.
\end{lemma}
\begin{proof}
For $x\in V_I$, jumps of $P$ below $I$ disappear in $P_{>\ell_x}$.
An isolated jump above $I$ contributes no edge to $U_xP_{>\ell_x}$,
since $U_x$ ends in $I$ and edges never cross blocks.
Neither kind of jump can change the indicator in~\eqref{eq:labels}.
Since the tests depend only on the tag and the edge list, it
suffices to vary $P|_I$. If $I$ contains an edge, $E$ determines
$P|_I$ completely. Otherwise the empty block gives one vector,
and it remains to vary a single jump $t=(i,c)$ in $I$.

\emph{Position.}
There are at most $k$ distinct levels $\ell_x$ in this group.
They divide $I$ into at most $k+1$ intervening intervals and at
most $k$ singletons. Fix one of these at most $2k+1$ cases for
$i$. If $i<\ell_x$, the jump disappears in $P_{>\ell_x}$.
If $i=\ell_x$, the indicator in~\eqref{eq:labels} is zero.
Only points with $i>\ell_x$ remain to be considered.

For such an $x$, let $a_x$ be the last jump of $U_x$ and let
$E^+$ be the fixed list of edges in blocks above $I$. Because
$a_x$ and $t$ lie in $I$ and $P$ has no other jump in $I$,
\[
      E(U_xP_{>\ell_x})=E(U_x)\cdot(a_x\to t)\cdot E^+ ,
\]
where the dots denote concatenation. The tests on $E(U_x)$ are fixed.

\emph{The new edge.}
At $a_x\to t$ there are at most two tests. Their rows depend
only on $z_x$, $\ell_x$ and $E(U_x)$, hence are fixed as $i,c$
vary in the given case. Across all these points we read at most
$2k$ fixed rows of $D$ in the same column $c$. By
Lemma~\ref{lem:D}(iii) there are at most $(2k+1)^{10}$ possible
vectors of answers.

\emph{Later edges.}
Fix a test on an edge of $E^+$ with lower level $j$. Its upper
color is fixed. A window omitting $a_x\to t$ gives a fixed test.
If the window contains this edge, the only part of its key
that can vary is $\beta_{H(j,\ell_x)}(t)$, since $t$ occurs
only as an upper jump. Write $H(j,\ell_x)=(v,q)$. With the other
entries fixed, the test accepts both bit values, neither, or
just one. Acceptance therefore imposes no restriction, an
impossible condition, or one of the two inequalities
$\phi(t)_v\ge q$ and $\phi(t)_v<q$.

Intersect all the conditions for a given $x$. Each coordinate
receives only lower and upper bounds, whose intersection in
$[s]$ is an interval, possibly empty. Thus the later tests for
$x$ all pass exactly when $\phi(t)$ lies in a box
$B_x=\prod_{v=1}^{54}J_{x,v}\subseteq[s]^{54}$. A test that
always fails gives the empty box.

Along coordinate $v$, membership in each interval $J_{x,v}$
changes at most twice. Cutting at all changes gives at most $2k+1$
pieces. On each product of pieces, membership in every $B_x$ is
constant. Thus the later tests give at most $\bigl(2k+1\bigr)^{54}$
vectors of outcomes, one bit per point. Combining the three counts
and allowing the empty block gives at most
\[
          1+(2k+1)(2k+1)^{10}(2k+1)^{54}\le(k+2)^a
\]
labelings for an absolute constant $a$.
\end{proof}

The sets $V_{I_q}$ partition $V$. A vector in $\Lab_E$ is
determined by its restrictions to these sets. Multiplying the
bounds in Lemma~\ref{lem:single} gives
\begin{equation}\label{eq:fixed}
            |\Lab_E|\le\prod_{q=1}^n(k_q+2)^a,
            \qquad k_q=|V_{I_q}|.
\end{equation}

\section{Counting Edge Lists}\label{sec:count}

We now bound $|\Lists(Z)|$ for every set $Z$ of $b=Bn$ tags,
where $B$ is a sufficiently large fixed integer. Put $u=s^2$.
For now let $2u\le r<W\le L$. We choose $H$ so that a few keys
determine a long interval of edges up to a few missing jumps.
We then choose $h$ so that for each $Z$ the keys needed for this
reconstruction can be drawn from a small set.

Fix $w\in\{r,W\}$. Number any segment of $3w$ consecutive edges
locally from $1$ to $3w$. Call the width-$w$ keys at positions
$2w+1,\ldots,3w$ its \emph{final keys}. The key at $2w+k$ reads
positions $k$ through $2w+k-1$. For every $k\in[w]$ this window
contains positions $w+1,\ldots,2w$, the \emph{middle third}.
Thus all $w$ final keys read every edge in the middle third.
They depend only on the segment and are distinct because they
store distinct lower levels.

\begin{lemma}\label{lem:H}
There exists a map $H$ such that for both widths $w$ and every
segment of $3w$ consecutive edges, any $u$ final keys and their
positions determine all lower jumps in the middle third and all
upper jumps there except at fewer than $u$ positions. The same
data determine the exceptional positions.
\end{lemma}
\begin{proof}
For a set $J$ of $u$ levels, call a level $i$ exceptional if
\[
                \{H(j,i):j\in J\}\ne[54]\times[s].
\]
We want fewer than $u$ exceptional levels for every $J$. Choose
the entries of $H$ independently and uniformly. If the desired
property fails, there are sets $J,I$ of $u$ levels each and
comparisons $\alpha_i\in[54]\times[s]$ for $i\in I$ such that
$H(j,i)\ne\alpha_i$ for all $(j,i)\in J\times I$. These are
$u^2$ distinct entries even if $J$ and $I$ overlap. A union bound
over $J,I$ and the missing comparisons gives failure probability
at most
\[
  L^{2u}(54s)^u\left(1-\frac1{54s}\right)^{u^2}
     \le \exp\bigl(O(s^2\log s)-s^3/54\bigr)=o(1).
\]

Fix such an $H$ and let $J$ be the set of $u$ lower levels stored
in the given keys. Consider an edge $a\to b$ at middle position
$q$. Since the window at $2w+k$ starts at $k$, its entry $q-k+1$
gives $a$ and $\beta_{H(j,\ell(a))}(b)$ by~\eqref{eq:record},
where $j$ is the lower level stored in that key. In particular
we know $\ell(a)$ and can check whether it is exceptional for $J$.
If it is not, the $u$ bits include all $54s$ comparisons, which
determine $b$. Distinct middle positions have distinct lower levels,
so fewer than $u$ upper jumps remain unknown.
\end{proof}

The map $h$ controls which keys can occur in lists from $\Lists(Z)$.
At every tested edge, its upper color must pass the test for all
tags in $Z$ at once. We use the following necessary condition.

\begin{definition}[Available key]\label{def:available}
For $Z\subseteq\Tags$, a key $\kappa\in\mathfrak K$ is
\emph{available} for $Z$ if there is a color $c\in[C]$ such that
$D(h(z,\kappa),c)=0$ for all $z\in Z$.
\end{definition}

Fix $H$ as in Lemma~\ref{lem:H}. Every final key of every segment
in a list from $\Lists(Z)$ is available for $Z$, with the upper
color at its own edge as a witness. To apply Lemma~\ref{lem:H}
we need only $u$ keys per segment. We will find a single small
set of keys for each $Z,w$ that contains at least half of the
final keys of every such segment.

\begin{lemma}\label{lem:interval}
For each sufficiently large fixed $B$ and all sufficiently
large $s$ there exists a single $h$ such that for every
$w\in\{r,W\}$ and every $Z\subseteq\Tags$ of size $b=Bn$,
the segments of $3w$ consecutive edges in lists from $\Lists(Z)$
have at most $n^{13u}$ distinct middle thirds.
\end{lemma}
\begin{proof}
Choose the values $h(z,\kappa)$ independently and uniformly in
$[C]$. Fix $Z$ and a key $\kappa$. The $b$ distinct tags give
$b$ independent draws of row indices, with replacement. By Lemma~\ref{lem:D}(i) a
fixed color passes all of them with probability at most $(1-p/2)^b$.
A union bound over colors gives
\[
      \Pr[\kappa\text{ is available}]
        \le C(1-p/2)^b\le n^4 e^{-bp/2}=n^{4-B/4}.
\]
Availability events for distinct keys use disjoint entries of $h$
and are independent.

\emph{Bounding the number of new keys.}
Put $K=n^3$. Fix $w$ and consider all segments of length $3w$
in edge lists of arbitrary words, before imposing any tests.
There are at most $(LC)^{6w}=n^{36w}$ possible segments, since
each of the $3w$ edges has two endpoints. The final keys of
each candidate segment are already determined by $H$.

Consider any ordered sequence of $K$ such segments in which
each contributes at least $w/2$ final keys that did not occur
as final keys of earlier segments. The sequence contains at
least $Kw/2$ distinct final keys. For fixed $Z$, the probability
that they are all available is at most $(n^{4-B/4})^{Kw/2}$.
There are at most $|\Tags|^b=3^{bL}$ choices for $Z$. Taking
a union bound over $Z$, both widths and all candidate sequences
gives probability at most
\[
  3^{bL}\sum_{w\in\{r,W\}} n^{36wK}(n^{4-B/4})^{Kw/2}
    =3^{BK}\sum_{w\in\{r,W\}} n^{(38-B/8)wK}=o(1).
\]
Here $bL=BK$ and $38-B/8<0$ for sufficiently large fixed $B$.
Fix an $h$ for which no such sequence has all its final keys
available for the same $Z$.

\emph{One set of keys for all segments.}
Fix $Z,w$ and start with $\keys=\varnothing$. As long as a
segment in a list from $\Lists(Z)$ has at least $w/2$ final
keys outside $\keys$, choose one such segment and add all its
final keys to $\keys$. Every added key is available for $Z$.
Thus the process stops in fewer than $K$ steps. We have
$|\keys|\le Kw$ since each step adds at most $w$ keys.
By the stopping rule $\keys$ contains at least $w/2$ final keys
of each segment.

Fix this set $\keys$ and an ordering of it once for the given
$Z,w$. For each segment, specify $u\le w/2$ of its final keys
in $\keys$ by giving their indices in this ordering and their
positions among the $w$ final keys. This gives at most $(Kw^2)^u$
possibilities. By Lemma~\ref{lem:H} the only remaining choices
in the middle third are fewer than $u$ upper jumps in known
positions. Each has $LC$ possibilities. Since every segment
uses the same ordered set $\keys$, the total number of middle
thirds is at most
\[
                    (Kw^2LC)^u\le n^{13u},
\]
using $K=n^3$, $w\le L=n^2$ and $LC=n^6$.
\end{proof}

We use two widths because the middle-third bound leaves the
ends of a list uncontrolled. We first apply it at width $W$
and then use width $r$ on the two ends.

\begin{lemma}\label{lem:count}
For every sufficiently large fixed $B$, we can choose $r,W,H,h$
so that, as $s\to\infty$,
\[
        \max_{\substack{Z\subseteq\Tags\\|Z|=Bn}}
                |\Lists(Z)|\le 2^{o(n)}.
\]
\end{lemma}
\begin{proof}
Fix widths $2u\le r<W\le L$ and choose $H,h$ by
Lemmas~\ref{lem:H} and~\ref{lem:interval}. Fix $Z$ of size $Bn$.
Starting at the left end of a list, divide it into consecutive
intervals of $w$ edges and a remainder of length less than $w$.
Each full interval with two full neighbors is the middle third of
the segment formed by these three intervals, so it has at most
$n^{13u}$ choices by Lemma~\ref{lem:interval}.
Keep the first full interval at one end and the last full interval
together with the remainder at the other. These pieces have total
length less than $3w$. If there are fewer than three full intervals,
simply keep the whole list as one piece.

First apply this division with $w=W$. The list has length at
most $L$ since the lower levels are distinct. Hence we count at
most $L/W$ middle thirds and keep fewer than $3W$ edges in at
most two pieces. Apply the same division with $w=r$ to each of
these pieces. This gives at most $3W/r$ further middle thirds
and leaves fewer than $6r$ edges in total. Each remaining edge
has at most $(LC)^2=n^{12}$ choices.

The list length fixes all interval boundaries. Multiplying the
bounds for individual intervals can only overcount, so
\[
 |\Lists(Z)|\le (L+1)\,n^{13u(L/W+3W/r)}\,n^{72r}.
\]
Taking logarithms gives
\[
 \log|\Lists(Z)|=O\left(\left(u\frac{L}{W}+u\frac{W}{r}+r\right)
                        \log n\right).
\]
It suffices to balance the three quantities $L/W$, $W/r$ and $r$.
Their product is $L=s^{18}$, so take $r=s^6$ and $W=s^{12}$.
Then $2u\le r<W\le L$ and all three quantities equal $s^6$.
Since $u=s^2$ and $n=s^9$, we obtain
$\log|\Lists(Z)|=O(s^8\log s)=o(n)$ uniformly in $Z$.
\end{proof}

\section{Proof of the Main Theorem}\label{sec:finish}

Let $a$ be the absolute constant in Lemma~\ref{lem:single}.
It is independent of the widths and of $H,h$. Choose an integer
$B$ large enough for Lemma~\ref{lem:count} and such that
$2^B>(B+2)^a$. For all sufficiently large $s$, put $n=s^9$.
Choose $D$ by Lemma~\ref{lem:D} and then $r,W,H,h$ by
Lemma~\ref{lem:count}. The tests in Section~\ref{sec:tests}
satisfy Definition~\ref{def:accept}, so Lemma~\ref{lem:teach}
gives $\best(\C)\ge n^2$.

Suppose $\C$ shatters $2Bn+2$ points. Apply Lemma~\ref{lem:extract}
with $b=Bn$ and fix the resulting $Z,V$ and words $U_x$. Put
$k_q=|V_{I_q}|$. Combining~\eqref{eq:split} and~\eqref{eq:fixed}
with Lemma~\ref{lem:count} gives
\[
  2^{Bn}
  \le |\Lists(Z)|\prod_{q=1}^n(k_q+2)^a
  \le 2^{o(n)}\left(\frac{1}{n}\sum_{q=1}^n(k_q+2)\right)^{an}
  =2^{o(n)}(B+2)^{an},
\]
where we used the arithmetic--geometric mean inequality and
$\sum_{q=1}^n k_q=|V|=Bn$. Taking $n$th roots gives
$2^B\le 2^{o(1)}(B+2)^a$, contradicting the choice of $B$ for
large $n$. Hence $\VC(\C)\le 2Bn+1$.

\begin{samepage}
For a sufficiently large integer $d$ put
$s=\lfloor((d-1)/(2B))^{1/9}\rfloor$. Then
$n=s^9=\Theta(d)$ and $2Bn+1\le d$. Choose $T$ disjoint from $X$
with $|T|=d-\VC(\C)$ and set
\[
 \widehat{\C}=\{g\in\{0,1\}^{X\cup T}:g|_X\in\C\}.
\]
A set $S\subseteq X\cup T$ is shattered by $\widehat{\C}$ exactly
when $S\cap X$ is shattered by $\C$, since all labels on $T$ are
free. Hence $\VC(\widehat{\C})=\VC(\C)+|T|=d$. If $S$ teaches
$g\in\widehat{\C}$, then $S\cap X$ teaches $g|_X$ in $\C$.
Indeed, any competing concept agreeing on $S\cap X$ could be
extended by $g|_T$ to agree on $S$. Lemma~\ref{lem:teach} now
gives $|S|\ge |S\cap X|\ge n^2=\Omega(d^2)$, proving
Theorem~\ref{thm:main}.\qed
\end{samepage}

\section*{AI Disclosure}
GPT-6.3 Astra provided the proof of the main theorem. The authors have verified the mathematical arguments and revised
the exposition for clarity. The authors take full responsibility for the final text and results.

\end{document}